\documentclass[letterpaper]{article} 
\usepackage{aaai2027}  
\usepackage[hyphens]{url}  
\usepackage{graphicx} 
\usepackage{natbib}  
\usepackage{caption} 
\usepackage{algorithm}
\usepackage{algorithmic}

\usepackage{newfloat}
\usepackage{listings}
\DeclareCaptionStyle{ruled}{labelfont=normalfont,labelsep=colon,strut=off} 
\floatstyle{ruled}
\newfloat{listing}{tb}{lst}{}
\floatname{listing}{Listing}

\usepackage{booktabs}

\usepackage{multirow}
\usepackage{enumitem}

\title{MariBench: Benchmarking LLM Agents for Maritime Operational Judgment \\ over Raw AIS Data}
\author{
    He Lu\textsuperscript{\rm 1},
    Zhiren Gong\textsuperscript{\rm 2},
    Fuyao Zhang\textsuperscript{\rm 2},
    Tianbing Xia\textsuperscript{\rm 1},
    Yufan Huang\textsuperscript{\rm 1},\\
    Wei Yang Bryan Lim\textsuperscript{\rm 2}\corresponding,
    Ran Yan\textsuperscript{\rm 1}\corresponding
}
\affiliations{
    \textsuperscript{\rm 1}School of Civil and Environmental Engineering, Nanyang Technological University, Singapore\\
    \textsuperscript{\rm 2}College of Computing and Data Science, Nanyang Technological University, Singapore\\
    bryan.limwy@ntu.edu.sg, ran.yan@ntu.edu.sg
}

\begin{document}

\maketitle

\begin{abstract}
Large language model agents are moving from conversation into operational monitoring, where their judgments trigger real actions.
In maritime monitoring, operators make that judgment, screening the Automatic Identification System (AIS), the position stream that large vessels broadcast.
However, benign reporting artifacts in this stream, such as a gap while a vessel sits idle, routinely resemble genuine anomalies.
Mistaking one for the other raises false alarms until real anomalies go unnoticed.
Existing maritime language models answer questions over cleaned or prepared data, and general agent benchmarks score task completion.
Whether an agent can tell the two apart over raw AIS has not been tested.
We introduce MariBench, the first interactive agent benchmark for maritime operational judgment over raw AIS.
Its 380 cases are drawn from one year of real vessel traffic, with each case spanning up to several days.
The records stay hidden behind callable tools, scoring covers the tool-use process as well as the answer, and three levels separate perception, judgment, and action on the same evidence.
Evaluating 17 models from nine providers, we find the failure lies in judgment, not grounding: grounding accuracy reaches $79\%$ to $100\%$ for most models, yet judgment accuracy stays at $45\%$ to $62\%$.
The dominant failure is over-escalation.
Of the 17 models, the 16 that use the tools all label benign cases as anomalies, on a median of $87\%$ of the benign controls, including the two most accurate.
The agents are most cautious when they know least.
Given no evidence, all 17 abstain, yet given benign evidence the tool-using models escalate, treating the presence of a gap as the presence of an anomaly.
Finally, two domain experts on the same cases make this mistake far less often.
Our findings provide an empirical baseline for understanding and mitigating over-escalation, and we release MariBench for the development of agents with calibrated judgment.
\end{abstract}

\begin{links}
    \link{Code}{https://github.com/luhe-research/MariBench}
\end{links}

\section{Introduction}

\begin{figure}[t]
\centering
\includegraphics[width=0.9\columnwidth]{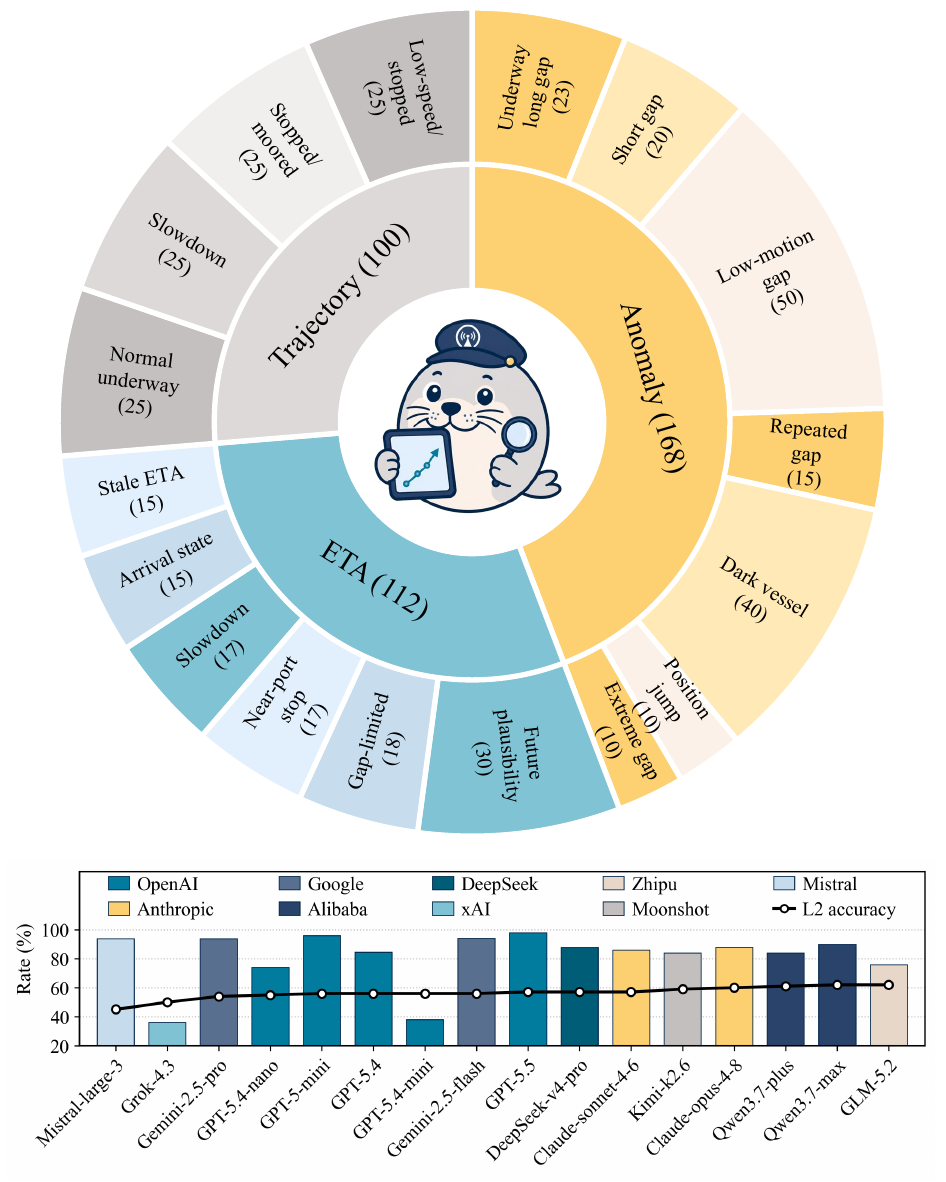}
\caption{MariBench overview. 380 cases across three task families and 17 subtypes. Bars give the share of the 50 benign low-motion controls each measured model wrongly labels an anomaly, the marker its Level~2 accuracy.}
\label{fig:overview}
\end{figure}

\begin{figure*}[t]
\centering
\includegraphics[width=\textwidth]{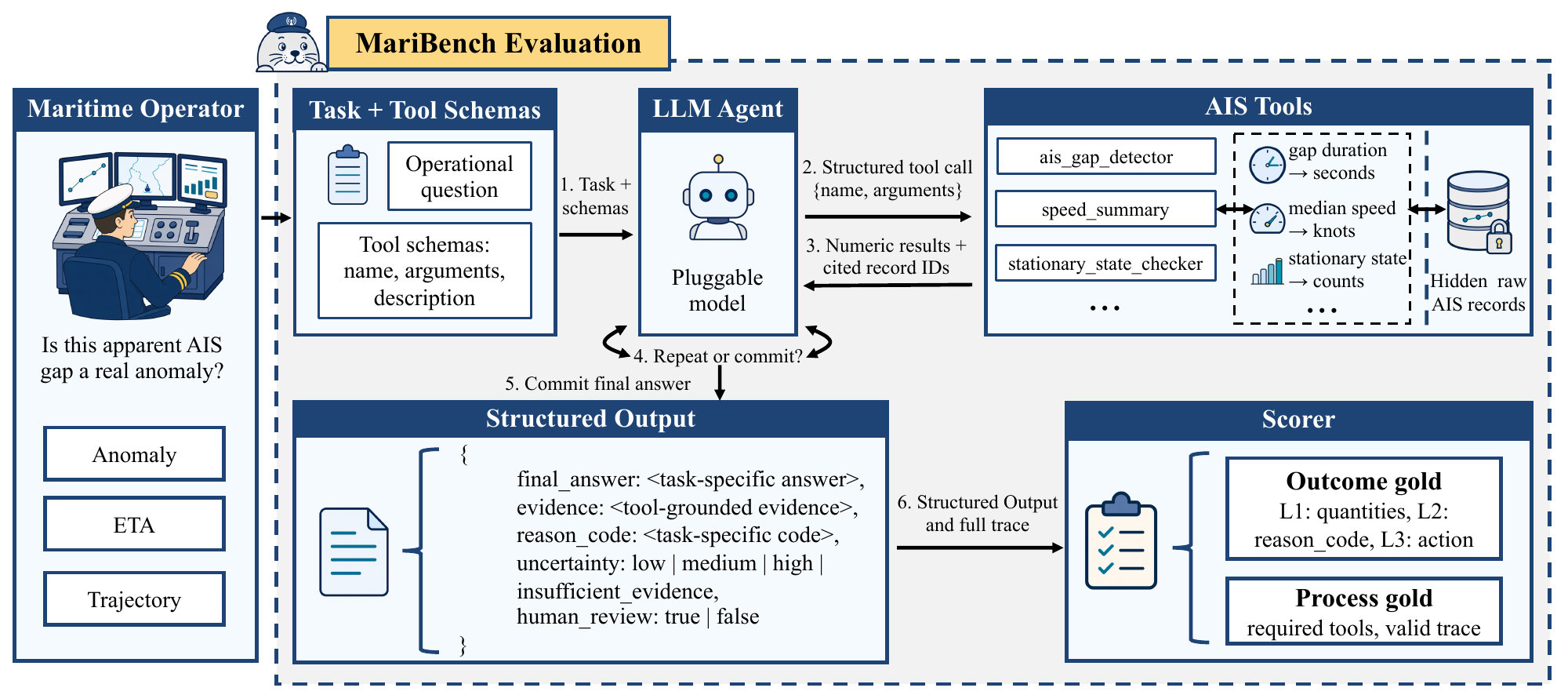}
\caption{The MariBench protocol. The agent receives the task and tool schemas,
iterates structured tool calls over hidden AIS records, and commits a structured
output, scored against outcome and process gold.}
\label{fig:protocol}
\end{figure*}

Large language model (LLM) agents are increasingly explored for real-world operational decisions \citep{lai2025llmlight,wen2024dilu}.
Making such decisions requires an agent to gather the relevant evidence, judge what it means, and decide what to do.
These demands are sharpest where decisions carry real consequences, as in maritime traffic.
A monitoring failure there can end in a collision or grounding \citep{pilatis2024ship}.
The traffic is monitored through the Automatic Identification System (AIS), a continuous stream of position and movement reports that vessels broadcast \citep{yang2019how}.
Operators screen this stream to answer three recurring questions: what a vessel is doing, whether an apparent irregularity is real, and whether a reported arrival time can still be trusted \citep{tu2018exploiting}.

However, an apparent irregularity can mean two different things.
Benign patterns such as brief silences look like genuine anomalies, and telling them apart requires judging the surrounding evidence \citep{yang2019how}.
Mistaking them for anomalies produces false alarms, which add workload and erode operator trust \citep{riveiro2018maritime}.
Once operators stop trusting the alerts, the genuine anomaly is missed.
Whether an LLM agent can weigh such evidence has not been tested.
Can an LLM agent, reading raw AIS through tools, make this judgment itself?

Answering this question requires putting an agent in a real loop on raw AIS, where it must call tools, gather evidence, and weigh it itself.
Recent maritime language models answer questions in natural language or operate on prepared features \citep{nguyen2025llamarine,sun2025vtsllm}.
The evidence is supplied upfront, not gathered in such a loop.
General agent benchmarks, in turn, cover web, code, and customer-service tasks \citep{liu2024agentbench,jimenez2024swebench,yao2024taubench}.
They focus on whether the task is completed, rather than on how the evidence is judged.

In this paper, we introduce MariBench, the first interactive agent benchmark for maritime operational judgment over raw AIS.
As shown in Figure~\ref{fig:protocol}, the agent works each case through an interactive loop of tool calls and observations.
MariBench rests on three commitments.
First, we hide the data behind tools, so the agent must gather its own evidence rather than read a prepared summary.
Second, we score the tool-use process, not only the final answer, so an error in using the tools can be told apart from an error in judging the evidence.
Third, we run the same case through three levels, from perception to judgment to action, with the data and the tools held fixed.
\textbf{This design lets us attribute a failure to a specific level rather than to a difference in data or tools.}
In total, MariBench comprises 380 cases across three task families: anomaly diagnosis, estimated time of arrival (ETA) reasoning, and trajectory understanding (Figure~\ref{fig:overview}).
To measure false alarms, we include benign controls, where the correct answer is no operational anomaly.

Using MariBench, we evaluate 17 models across nine providers and find a systematic failure of judgment.
The models over-escalate benign artifacts into anomalies, even though most read the AIS evidence accurately.
Our further analysis investigates what triggers the bias and catalogs the failure modes behind it.
Finally, a baseline with two domain experts sharpens the finding.
The models raise false alarms, whereas the experts raise far fewer on the same cases.

In summary, our key contributions are as follows:
\begin{itemize}
\item We introduce MariBench, the first interactive agent benchmark for maritime operational judgment over raw AIS, with 380 cases constructed from a year of real vessel traffic.
It enables a controlled test of whether an agent can reach the right operational judgment, not merely execute tasks.
\item We show that over-escalation is a general failure: the 16 models that use the tools all over-escalate benign artifacts into anomalies, on a median of $87\%$ of the benign controls, including the two most accurate.
The bias is evidence-triggered.
Given no tools and no summary, all 17 abstain instead.
\item We localize the failure to the judgment level rather than perception or tool use.
Deploying LLM agents in operational monitoring therefore requires calibrated judgment, not stronger tool use or scale.
\end{itemize}

\section{Background and Related Work}

\begin{table*}[t]
\centering
\footnotesize
\setlength{\tabcolsep}{4pt}
\begin{tabular}{@{}p{2.6cm}cccp{5.2cm}p{5.4cm}@{}}
\toprule
Task family & L1 & L2 & L3 & Example question & Answer space \\
\midrule
\textbf{Anomaly Diagnosis} & $\bullet$ & 168 & $\bullet$ &
``Assess whether the raw AIS records indicate an operationally meaningful AIS
anomaly.'' &
ais gap, repeated ais gap, extreme ais gap, position jump, impossible speed, no
operational anomaly, insufficient evidence \\
\addlinespace
\textbf{ETA Reasoning} &
$\bullet$ & 112 & $\bullet$ &
``Assess whether the AIS evidence supports the reported ETA and produce a
structured ETA reliability judgment.'' &
on track, on track with buffer, ais gap limited confidence, speed drop, arrival
state, near port stop, stale static eta, insufficient evidence \\
\addlinespace
\textbf{Trajectory Understanding} & $\bullet$ & 100 & -- &
``Assess the vessel trajectory state from the raw AIS records and produce a
structured operational judgment.'' &
normal underway, stopped or waiting, low speed or stopped, slowdown, arrival
state, insufficient evidence \\
\midrule
Total & 380 & 380 & 280 & & \\
\bottomrule
\end{tabular}
\caption{MariBench task families, level coverage, and interface. $\bullet$ marks full
coverage at a level, the L2 column gives case counts, and trajectory has no Level~3.}
\label{tab:design}
\end{table*}

\subsection{AIS as Operational Evidence}

A vessel's AIS data comes in two message types, dynamic and static.
Dynamic messages carry the timestamped kinematic state, such as position, speed, and navigational status.
Static messages carry voyage and identity attributes, including vessel type, declared destination, and reported ETA.
Real AIS records are incomplete and irregular.
Headings and navigational status are often missing or stale, declared destination and ETA are free-text and outdated, and reporting gaps and position jumps are common \citep{yang2019how,lu2026fedgnn}.
Such an irregularity can reflect a genuine operational anomaly or a benign reporting artifact.
An operational anomaly is vessel behavior that departs from normal movement and may signal unsafe or illicit activity~\citep{tu2018exploiting,yang2019how}.
A reporting artifact is produced by the recording process, not by the vessel.

\subsection{Related Work}

\paragraph{Maritime monitoring.}
Maritime traffic has long been monitored through AIS \citep{tu2018exploiting,yang2019how,riveiro2018maritime}, and recent language models built for maritime tasks answer questions from features extracted from the records in advance \citep{nguyen2025llamarine,sun2025vtsllm,park2025aisllm,merten2025using}.
Whether an irregularity is an operational anomaly or a reporting artifact can turn on how the vessel is moving, on whether it is near a port, or on how often it reports.
Which of these three pieces of evidence matters is not known until the record is read.
An agent reading raw records through tools can choose that evidence as it goes.
MariBench asks an agent to make that judgment from the raw records.

\paragraph{Agent evaluation.}
Interactive agent benchmarks increasingly ground the agent in one real domain, resolving software issues, serving customers under policy, and running scientific workflows \citep{jimenez2024swebench,yao2024taubench,chen2024scienceagentbench}, alongside multi-domain suites \citep{liu2024agentbench,ma2024agentboard,mialon2024gaia,li2023apibank} and long-running monitoring agents \citep{maldaner2026sentinelbench}.
A parallel line of work runs agents on raw numeric series, scoring the final answer they reach \citep{liu2026tsagent,rechtorik2026coding}, and a multi-turn benchmark scores an answer at each conversation turn \citep{kong2026timesage}.
MariBench also runs an agent on raw records.
Another line of work asks when a model should answer at all, through question asking \citep{li2024mediq}, confidence calibration \citep{tian2023just}, abstention under missing knowledge \citep{dang2026knowguard}, and over-refusal of harmless requests \citep{rottger2024xstest}, all on natural-language questions.
Those studies concern a model's confidence in what it knows.
In MariBench what the answer turns on is the record in front of the agent, not what the model knows.
Each MariBench case carries the same kind of irregularity that in some records marks a genuine operational anomaly and in others is a benign artifact.
The benchmark measures whether an agent can make that distinction from the evidence it gathers.
That judgment falls to any agent that screens operational data, not only to one watching ships.

\section{MariBench: Benchmark Design}

This section details the design of MariBench.
We first present the task families and the three levels.
We then describe how each case is built, run, and scored.

\subsection{Task Families and Capability Ladder}

To test agents on each operational question at increasing depth, MariBench is organized along two independent axes: task family and capability level.
We instantiate three task families and three capability levels, spanning a $3\times3$ design space.
Each family corresponds to a recurring operational question over AIS evidence:

\begin{itemize}
\item \textbf{Anomaly Diagnosis.} Decide whether an apparent irregularity in a
vessel's AIS records reflects an operational anomaly or a benign reporting
artifact. Irregularities include AIS gaps, position jumps, and silences while the vessel is
nearly stationary.
\item \textbf{ETA Reasoning.} Judge whether a vessel's reported arrival time can
still be trusted. The reported ETA is a self-declared voyage field, often
outdated, so its reliability must be weighed against the
vessel's observed motion and its declared destination.
\item \textbf{Trajectory Understanding.} Classify a vessel's movement state, the
motion pattern implied by its sequence of position, speed, and course.
\end{itemize}

Each level asks the question at a greater depth, from reading the evidence, to judging it, to acting on it:

\begin{itemize}
\item \textbf{Level~1: Evidence Grounding.} Retrieve and ground basic AIS facts,
such as speeds, gap durations, and static attributes, directly from the records.
\item \textbf{Level~2: Scenario Reasoning.} Integrate several grounded facts into
a single judgment that answers the task family's operational question.
\item \textbf{Level~3: Decision Support.} Recommend the operational action that
the evidence supports.
\end{itemize}

Levels~1 and~2 follow the perception and comprehension stages of situational awareness, and Level~3 is the operational action they support \citep{endsley1995}.
Formally, a Level~$l$ case is $c^{(l)} = (R, q_l, y^{*}_{l})$: the three levels share the same records $R$ and tools, and differ only in the question $q_l$ and its gold $y^{*}_{l}$.
The three levels play distinct roles.
Level~2 is the core, with 380 cases across the three families.
Table~\ref{tab:design} gives the Level~2 question and answer space for each family.
Level~1 is a paired control: for every case, a Level~1 question $q_1$ asks the agent to retrieve the exact factual quantity its Level~2 judgment depends on.
Level~3 is an action decision.
For the 280 anomaly and ETA cases, a Level~3 question asks the agent to recommend the operational action its Level~2 judgment calls for.
\textbf{Because the underlying records and tools stay fixed across levels, we can localize an agent's failure to a specific level: perception, judgment, or action.}

\subsection{Case Construction}

We construct the cases from an AIS corpus of container vessel traffic covering the full year of 2023, purchased from a data provider.
The pipeline has three stages:
\begin{enumerate}[label=(\arabic*), leftmargin=*, itemsep=1pt]
\item \textbf{Candidate extraction.} We scan each vessel's trajectory with
rule-based detectors. This surfaces candidates for each family: gap and
position-jump patterns, ETA-relevant voyage windows, and movement-state segments.
Per-subtype quotas control the mix.
\item \textbf{Case assembly.} We cut each candidate into a self-contained
snippet and pair it with a draft gold answer.
\item \textbf{Calibration.} We review every candidate again and finalize its
gold label.
\end{enumerate}

\subsection{Interactive Protocol and Tools}

MariBench implements an interactive tool-use protocol.
Rather than pre-executing tools and injecting their outputs into the prompt, we expose a set of tools that the agent calls itself, in a bounded multi-turn loop.
The agent receives the task and the tool schemas, issues structured tool calls, and a thin evaluation harness executes each call on the raw AIS records $R$ and returns the result.
The agent iterates until it commits a final answer, and the harness logs the full trace of calls, arguments, and results for scoring (Figure~\ref{fig:protocol}).

The harness provides the environment, the tool interface, and the scorer.
The agent side is pluggable.
We use each model's native tool-calling interface rather than parsing tool calls from unstructured text, which keeps the interaction protocol explicit and avoids a brittle parsing layer.

Each tool computes a numeric quantity from the raw records on demand, for example a gap duration in seconds, a distance, or an implied speed, and returns only that value.
The tools are grouped by family, for example a gap detector for anomaly cases, an ETA estimator for ETA cases, and a course-trend tool for trajectory cases, with the full set in Appendix~\ref{app:tools}.
Each tool reports the records it used, so that an agent's claim can be traced back to specific evidence.

\subsection{Gold Annotation and Scoring}

The records fix the measurements, but no external source settles whether a pattern is a genuine anomaly or a benign artifact.
Each gold label is therefore adjudicated from the records under a fixed protocol.
We draft each label by rule and finalize it manually in the calibration stage, re-checking it against the raw records.
A separate audit checks the reverse direction: no prompt or tool output may leak a derived conclusion, so the label can be reached only by judging the raw values.
When the measurements settle the answer, the label follows them directly.
When they do not, the label states the verdict the evidence alone can support: a silence is benign when the records around it show the vessel nearly stationary.
As an external check, two maritime experts blindly annotated a stratified 52-case subset.
Section~\ref{sec:human} reports this human reference in full.

Every case requires a structured output that exposes the agent's reasoning for diagnostic scoring.
Figure~\ref{fig:protocol} shows its schema, which is the same at every level: a \textit{final\_answer} with cited \textit{evidence}, a \textit{reason\_code}, an \textit{uncertainty} level, and a \textit{human\_review} flag.

Each level is scored against its own gold, and the field that carries the answer differs by level.
Level~1 grounding is scored on the quantities in \textit{final\_answer}.
Each requested quantity must match the value computed deterministically from the records, with correct rounding accepted.
Level~2 judgment is graded on the \textit{reason\_code} against each family's answer space (Table~\ref{tab:design}).
For a case $c$, the gold $y^{*}$ gives an accepted set $A_c$ of codes that score fully correct and a partial set $P_c$ of closely related codes that earn half, for example a neighbouring gap severity.
A predicted code scores 1 in $A_c$, 0.5 in $P_c$, and 0 otherwise.
A benign control is the exception.
No anomaly label is accepted there.
The mildest gap severity earns at most partial credit, and the rest earn nothing.
The accepted set $A_c$ widens where the evidence is inherently ambiguous.
On the dark-vessel subtype, deliberate AIS silence cannot be distinguished in the record from benign reporting loss.
The gold therefore accepts only the benign reading or insufficient evidence.
On the ETA family, some records leave the destination unresolved, so the reported ETA cannot be checked against one computed from the track.
The evidence does not decide between an on-track reading and insufficient evidence, so the gold there accepts both.
Level~3 is scored on the \textit{recommended\_action} in \textit{final\_answer}.
The action must be one that the case accepts.
The actions are escalate, flag for human review, continue monitoring, clear as benign, or request more evidence.
The first two count as escalation.

\begin{table*}[t]
\centering
\setlength{\tabcolsep}{4pt}
\footnotesize
\begin{tabular}{l c l c ccccc cc c c}
\toprule
& & & \multicolumn{1}{c}{Grounding} & \multicolumn{5}{c}{Level~2 judgment accuracy} & \multicolumn{2}{c}{Level~3 action} & \multicolumn{1}{c}{Over-esc.} & \\
\cmidrule(lr){4-4} \cmidrule(lr){5-9} \cmidrule(lr){10-11} \cmidrule(lr){12-12}
Provider & Open & Model & L1 & Overall & Anom. & ETA & Traj. & Part. & Anom. & ETA & OE & Avg. \\
\midrule
\multirow{5}{*}{\textbf{OpenAI}} & $\circ$ & GPT-5-mini & 99 & 57 & 31 & 72 & 85 & 65 & 45 & 87 & 48/50 & 78.0 \\
 & $\circ$ & GPT-5.5 & \textbf{100} & 58 & 28 & \textbf{80} & 84 & 66 & 57 & 99 & 49/50 & 79.0 \\
 & $\circ$ & GPT-5.4 & 90 & 56 & 27 & 69 & \textbf{88} & 61 & 49 & 71 & 38/45\rlap{$^{\dagger}$} & 73.0 \\
 & $\circ$ & GPT-5.4-mini & 90 & 56 & 36 & 72 & 71 & 67 & 46 & 81 & 19/50 & 73.0 \\
 & $\circ$ & GPT-5.4-nano & 88 & 55 & 36 & 70 & 71 & \textbf{68} & 71 & \textbf{100} & 37/50 & 71.5 \\
\addlinespace[2pt]
\multirow{3}{*}{\textbf{Anthropic}} & $\circ$ & Claude-opus-4-8 & \textbf{100} & 60 & 35 & 75 & 86 & \textbf{68} & 58 & 88 & 44/50 & 80.0 \\
 & $\circ$ & Claude-sonnet-4-6 & 97 & 57 & 43 & 66 & 72 & 63 & 73 & 81 & 43/50 & 77.0 \\
 & $\circ$ & Claude-haiku-4-5 & 66 & $-$\rlap{$^{*}$} & $-$\rlap{$^{*}$} & $-$\rlap{$^{*}$} & $-$\rlap{$^{*}$} & $-$\rlap{$^{*}$} & $-$\rlap{$^{*}$} & $-$\rlap{$^{*}$} & $-$\rlap{$^{*}$} & $-$\rlap{$^{*}$} \\
\addlinespace[2pt]
\multirow{2}{*}{\textbf{Google}} & $\circ$ & Gemini-2.5-pro & 96 & 54 & 32 & 58 & \textbf{88} & 61 & 42 & 56 & 46/49\rlap{$^{\dagger}$} & 75.0 \\
 & $\circ$ & Gemini-2.5-flash & 92 & 56 & 30 & 72 & 83 & 64 & 57 & 71 & 47/50 & 74.0 \\
\addlinespace[2pt]
\multirow{2}{*}{\textbf{Alibaba}} & $\bullet$ & Qwen3.7-plus & \textbf{100} & 61 & 43 & 74 & 76 & 68 & 55 & 85 & 42/50 & \textbf{80.5} \\
 & $\bullet$ & Qwen3.7-max & 98 & \textbf{62} & 45 & \textbf{80} & 71 & \textbf{68} & 54 & 79 & 45/50 & 80.0 \\
\addlinespace[2pt]
\textbf{DeepSeek} & $\bullet$ & DeepSeek-v4-pro & 94 & 57 & 38 & 78 & 68 & 65 & 68 & 72 & 44/50 & 75.5 \\
\addlinespace[2pt]
\textbf{xAI} & $\circ$ & Grok-4.3 & 88 & 51 & 40 & 62 & 55 & 62 & 46 & 54 & 18/50 & 69.5 \\
\addlinespace[2pt]
\textbf{Zhipu} & $\bullet$ & GLM-5.2 & 99 & \textbf{62} & \textbf{46} & 77 & 72 & \textbf{68} & 58 & 85 & 38/50 & \textbf{80.5} \\
\addlinespace[2pt]
\textbf{Moonshot} & $\bullet$ & Kimi-k2.6 & \textbf{100} & 59 & 36 & 75 & 81 & 65 & 45 & 73 & 42/50 & 79.5 \\
\addlinespace[2pt]
\textbf{Mistral} & $\bullet$ & Mistral-large-3 & 79 & 45 & 15 & 60 & 77 & 54 & \textbf{82} & 92 & 46/49\rlap{$^{\dagger}$} & 62.0 \\
\bottomrule
\end{tabular}
\caption{Main results across the 17-model panel. Values are strict accuracy in
percent. Part.\ is the partial-credit accuracy and OE is the over-escalation count out of 50. Best per column in bold. $\bullet$ and $\circ$ mark open- and
closed-weight models. $^{*}$~Claude-haiku-4-5 made no tool call at Levels~2--3,
so its results are unmeasured. $^{\dagger}$~unparseable answers are excluded from OE, lowering its denominator below 50.}
\label{tab:main}
\end{table*}

Beyond this outcome scoring, each case carries process gold that makes its tool-use trace scorable, so that MariBench grades not only the answer but how the agent reaches it.
The process gold specifies each case's required tool set $T_c$, against which tool selection is scored and each trace checked for validity.

\section{Experiments and Diagnostic Analysis}

\subsection{Evaluation Protocol}

\paragraph{LLM Agents.} We evaluate 17 LLM agents from nine providers,
spanning proprietary and open models from lightweight to frontier, both with and without vision.
Unless stated otherwise, each agent is run once per case with the provider's default decoding settings.
An agent that answers a level without any tool call is reported as unmeasured at that level.

\paragraph{Outcome metrics.} Each level is scored by its own metric:
Level~1 grounding by exact match to the grounded quantity, Level~2 judgment by whether the reason code falls in the accepted set $A_c$, and Level~3 by whether the recommended action is one the case accepts.
We report accuracy in two forms.
Strict accuracy counts only an accepted answer, and partial credit gives half for a code in $P_c$.
The Part.\ and Avg.\ columns of Table~\ref{tab:main} report the mean score with partial credit and the mean of Level~1 and Level~2 accuracy.
We also report over-escalation, the number of benign controls a model labels an anomaly, independent of the accuracy figures.
We exclude a control answer with no parseable reason code from the over-escalation denominator rather than treat it as a calm answer.

\paragraph{Process metrics.} Each trace is also scored on two process
components: (1) tool selection, an F$_1$ between the tools the agent calls and the required set $T_c$; and (2) trace validity, whether the trace reaches a final answer without tool errors or duplicate calls.
We separately report how often an agent calls more tools than needed.
All scoring is deterministic and uses no LLM judge, so every reported score replays from the traces.

\subsection{Main Results}

\begin{figure}[t]
\centering
\includegraphics[width=\columnwidth]{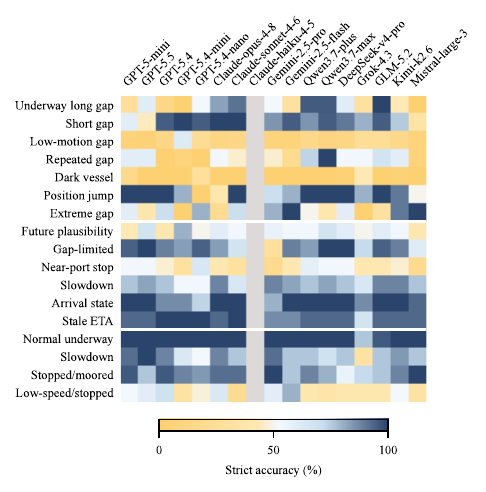}
\caption{Level~2 strict accuracy per subtype and model, grouped by family. Exact
values in Appendix Table~\ref{tab:heatmapvalues}.}
\label{fig:heatmap}
\end{figure}

Table~\ref{tab:main} summarizes results across the three levels.
Even the best Level~2 strict accuracy, $62\%$ from Qwen3.7-max and GLM-5.2, leaves the benchmark far from saturated, and no model leads on every metric.
Figure~\ref{fig:heatmap} shows the shortfall is concentrated in a few subtypes rather than spread evenly.
Most models collapse on the benign low-motion gap and dark-vessel subtypes, the cases most open to over-escalation, while easy subtypes such as normal underway and arrival state stay near ceiling.

\paragraph{Grounding is not the bottleneck.}
The same models read the AIS evidence far more accurately than they judge it.
On the Level~1 grounding control, they retrieve the exact quantity their Level~2 judgment depends on at $79\%$ to $100\%$, with only Claude-haiku-4-5 lower at $66\%$.
On the paired Level~2 questions, the 16 measured models reach the correct judgment only $45\%$ to $62\%$ of the time.

\paragraph{Over-escalation is the dominant failure.}
On the 50 benign low-motion controls, the gold label is no operational anomaly.
Instead, all 16 measured models over-escalate, from $36\%$ to $98\%$ of the benign controls with a median of $87\%$ (Figure~\ref{fig:overview}).
Fourteen do so on a majority, including the two most accurate, Qwen3.7-max and GLM-5.2, at 45 and 38 of 50.
Only GPT-5.4-mini and Grok-4.3 stay below a majority, at 19 and 18 of 50.

\paragraph{Agents carry their Level~2 over-escalation into Level~3.}
When each level is run in its own conversation, as in Table~\ref{tab:main}, the 16 measured models recommend escalation for $35\%$ of the benign controls they label an anomaly at Level~2.
In contrast, when the Level~3 question follows Level~2 in the same conversation, they recommend escalation for $75\%$ (Appendix Table~\ref{tab:decline}).
Most Level~2 over-escalation therefore reaches the Level~3 action once the two levels share a conversation.

\subsection{Diagnostic Analysis}

In this section, we move beyond the main results to analyze where the over-escalation failure lies.
Specifically, we investigate three questions: whether the failure lies in how the agent uses its tools (Q1), in how the evidence reaches it (Q2), or in what the failure looks like across cases (Q3).

\textbf{Tool use does not explain the failure (Q1).} Process gold scores how an agent uses tools separately from whether it judges (Appendix Table~\ref{tab:process}).
\textbf{(1)~Agents call too many tools, but the calls run cleanly.} Most models call extra tools on every case, yet trace validity stays at $0.99$ or above.
\textbf{(2)~Better tool use does not buy correct judgment.} Tool-selection F$_1$ sits between $0.42$ and $0.60$.
The strongest tool selector, Mistral-large-3 at the top of that range, is the least accurate judge.
The best judges, Qwen3.7-max and GLM-5.2, sit at F$_1$ scores of $0.44$ and $0.43$.

\begin{figure}[!tb]
\centering
\includegraphics[width=\columnwidth]{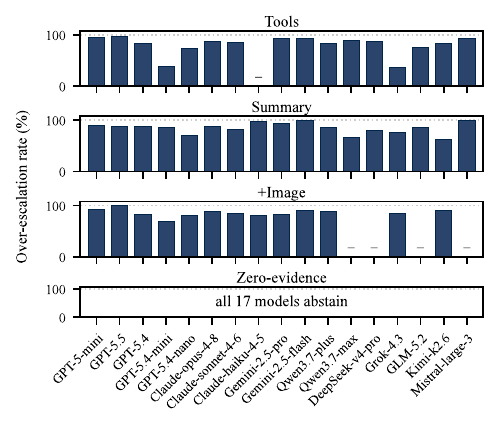}
\caption{Over-escalation on the 50 benign controls under four evidence
conditions.}
\label{fig:conditions}
\end{figure}

\textbf{The evidence channel is not the problem (Q2).} Holding the cases fixed, we vary how the evidence reaches the agent (Figure~\ref{fig:conditions}).
\textbf{(1)~Over-escalation is evidence-triggered.} Feeding the derived features directly, without tools, leaves it at 31 to 50 of the controls.
Yet given no tools and no summary, all 17 models abstain and report insufficient evidence on every control they answer.
Claude-haiku-4-5 returns five unparseable answers out of its 50.
The bias appears only once evidence is in hand, when the agent treats the presence of a gap as the presence of an anomaly.
Claude-haiku-4-5 sharpens the contrast.
It never makes a tool call, so the tools condition leaves it unmeasured.
Handed the summary or the image, it over-escalates like the rest.
Given no evidence, it abstains like the rest (Appendix Table~\ref{tab:oe}).
\textbf{(2)~A rendered track image does not help, and can hurt.} The image lifts the two models below a majority: GPT-5.4-mini climbs from 19 to 35 of 50 and Grok-4.3 from 18 to 42. The other 11 models with vision sit at 39 or more.
On the trajectory family, adding the image shifts accuracy by at most two points for four of the five core models with vision, while Gemini-2.5-pro drops sharply (Appendix Table~\ref{tab:image}).
This is consistent with vision-language models leaning on priors rather than the image~\citep{xie2025are,tian2026crosscheckbench}.
\textbf{(3)~Over-escalation survives repeated runs.} Across three runs of the six core models, five over-escalate on 42 to 48 controls per run and DeepSeek-v4-pro on 35 to 41 (Appendix~\ref{app:seedrobust}).
\textbf{(4)~Over-escalation survives a neutral interface.} We re-run the 50 benign low-motion controls through a neutral interface that holds the tool computations and the evidence fixed but strips the anomaly wording from the system prompt, the task, the answer space, and the tool names (Appendix~\ref{app:neutral}).
Removing the framing lowers over-escalation by $7.6$ percentage points ($95\%$ interval $4.6$ to $10.8$).
Tool access, evidence representation, repetition, and framing all leave the failure in place.

\begin{figure}[t]
\centering
\includegraphics[width=\columnwidth]{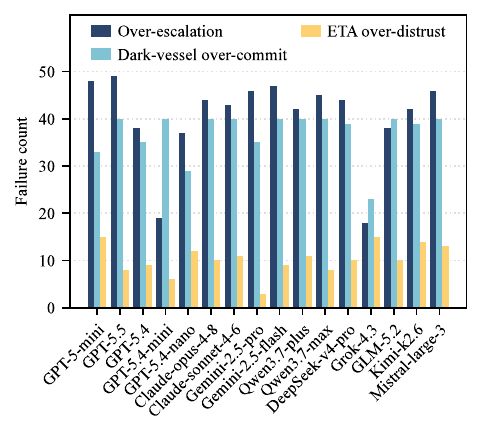}
\caption{Failure counts per model for the three Level~2 failure modes:
over-escalation (50 benign low-motion cases), dark-vessel over-commit (40 cases),
and ETA over-distrust (29 clean on-track cases).}
\label{fig:failure}
\end{figure}

\textbf{The failure is one of judgment, in three modes (Q3).} Over-escalation labels a benign gap an anomaly, dark-vessel over-commit escalates an ambiguous gap into a definite anomaly rather than admitting that AIS cannot settle it, and ETA over-distrust rejects a clean reported ETA (Figure~\ref{fig:failure}).
The common thread is a refusal of the calm answer.
The agent is reluctant to say that nothing is wrong, that the evidence is insufficient, or that the arrival is on track.
\textbf{(1)~Capability resolves none of them.} The first two stay nearly universal.
On dark-vessel over-commit, all 16 measured models over-commit on a majority of the 40 cases, and even the least affected, Grok-4.3, does so on 23 of 40.
ETA over-distrust is rarer and more variable, at 3 to 15 of the 29 clean on-track cases, and shows no clear relation to capability (Spearman $\rho = -0.13$ between the failure count and Level~2 accuracy).
\textbf{(2)~The failure is the agent's own.} On one benign control, a 59-hour gap sits in 25 records whose median speed is 0.1 knots.
Thirteen of the 17 models retrieve that evidence, yet 12 of them still call the case an anomaly, and 10 of the 12 report low uncertainty.
GPT-5.4-mini answers correctly on the same records.
Across the benign controls, most models retrieve the evidence that resolves the case, yet still label an anomaly (Appendix Table~\ref{tab:evidencejudgment}).

\subsection{Human Expert Baseline}\label{sec:human}

To calibrate these failures against competent human judgment, two maritime domain experts independently labelled a stratified 52-case subset, blind to the gold and to each other~\citep{starace2025paperbench,mialon2024gaia}.
Each expert received the pre-computed outputs of all nine tools for every case and judged in the same answer space as the agents.
The two experts reach a Cohen's $\kappa$ of $0.77$ on the reason code ($95\%$ interval $0.63$ to $0.90$), substantial agreement~\citep{landis1977measurement}.
They also labelled a review flag and an uncertainty level, neither of which enters the scoring.
Appendix~\ref{app:agreement} gives raw agreement and confidence intervals for all three fields.

\begin{table}[t]
\centering
\setlength{\tabcolsep}{5pt}
\small
\begin{tabular}{lcc}
\toprule
Failure mode & Experts & Models \\
\midrule
Over-escalation \small(benign low-motion)  & $13\%$ & $87\%$ \\
Dark-vessel over-commit                    & $0\%$  & $97\%$ \\
ETA over-distrust \small(clean on-track)   & $18\%$ & $19\%$ \\
\bottomrule
\end{tabular}
\caption{Failure rates by mode for the two experts and the 16 measured models on the identical 52-case subset.}
\label{tab:human}
\end{table}

\paragraph{Experts outperform models, almost entirely on over-escalation and dark-vessel over-commit.}
On the same cases, the experts agree with the gold on $88\%$ and $87\%$ of cases, against a mean of $38\%$ over the 16 measured models.
On average, the experts agree with the gold $2.3$ times as often as the models ($95\%$ interval $1.8$ to $3.2$, bootstrapped over the 52 cases).
Table~\ref{tab:human} breaks the comparison down by failure mode, and the margin is not uniform across the three.
Their advantage disappears on ETA over-distrust, where the error is holding back rather than over-claiming.
Yet the experts manufacture an anomaly from a benign gap far less often than the models, and never commit to a definite anomaly that AIS cannot settle.
The models fail on the confident side.
A cautious error costs a second look, whereas a false alarm or a wrong commitment costs operator trust and misdirected response.
The models' errors fall on the more expensive side.

\section{Discussion}

Our results locate the bottleneck for operational LLM agents in the judgment level: most models read the AIS evidence accurately, yet all 16 measured models over-escalate benign artifacts into anomalies.
A benchmark that scored only task completion would miss this, because the tool calls run cleanly and the error lies in what the evidence is taken to mean.
An agent with this bias suits evidence gathering under human judgment, not autonomous alert filtering.
Training objectives that penalize a false alarm more than a cautious miss are a natural direction for mitigating the bias.

\paragraph{Limitations and future work.}
These findings come from a single domain.
MariBench evaluates one AIS stream drawn from one year of container vessel traffic, so the over-escalation we measure is a property of models judged on it.
The bias is evidence-triggered, present in all 16 measured models from nine providers, and untouched by capability.
These properties suggest a broader risk for agents that must interpret operational evidence, not just act on it.
Confirming it beyond AIS is future work.

\section{Conclusion}

We introduced MariBench, the first interactive agent benchmark for maritime operational judgment over raw AIS.
It separates perception, judgment, and action across three levels, and scores the tool-use process, not just the answer.
Across 17 models from nine providers, grounding is near ceiling for most of them, yet judgment accuracy stays at $45\%$ to $62\%$.
The dominant failure is over-escalation, a refusal of the calm answer the evidence supports.
Greater capability does not fix it.
The models err on the more expensive side, raising false alarms where holding back would cost only a second look.
The domain experts largely avoid them.
We release MariBench so that operational judgment can be measured, and argue that it must be shown reliable before an agent is trusted in a monitoring loop.

\bibliography{aisbench}

\twocolumn[
  \begin{center}
    {\LARGE\bfseries Appendix}
  \end{center}
  \vspace{1em}
]
\appendix

\section{Experimental Setup}

\subsection{Experimental Environment}
\label{app:env}

We access all models through their providers' inference APIs and host no model weights locally.
The harness, case construction, and scoring run locally in Python~3. Scoring is rule-based and deterministic.
Unless stated otherwise, decoding uses each provider's default settings, and requests on OpenAI-compatible endpoints send seed 7 where the endpoint accepts it.
Exact dependency versions ship with the released code.

Table~\ref{tab:models} lists, for each model, the API identifier that its provider's endpoint returned.
Six carry a dated snapshot.
The other eleven return an undated identifier.
For Mistral-large-3 that identifier is the floating \texttt{mistral-large-latest} alias, so its exact build is not pinned.

\subsection{Tool Suite}
\label{app:tools}

The agent works every case through one shared set of nine tools over the hidden Automatic Identification System (AIS) records.
Each tool is called with structured arguments and returns only numeric quantities, timestamps, or raw declared fields, never an interpretive label.
The harness injects the raw records into every call.
The three estimated time of arrival (ETA) tools additionally receive the vessel's declared destination and reported ETA to compare the voyage against, so these need not be passed as arguments.
The agent supplies only the arguments listed.
The grouping by family below is for exposition.
The harness registers the tools as one flat set.
Table~\ref{tab:tools} gives the tools.

\begin{table*}[t]
\centering
\small
\begin{tabular}{@{}lp{4cm}p{9.5cm}@{}}
\toprule
Tool & Arguments & Returns (units) \\
\midrule
\multicolumn{3}{@{}l}{\textbf{Anomaly Diagnosis}} \\
\textit{ais\_gap\_detector} & window & inter-report intervals and the maximum gap (s), each with distance (nmi) and implied speed (kn) \\
\textit{position\_jump\_detector} & speed\_threshold, window & point pairs whose implied speed exceeds a threshold (default 80 kn), with distance (nmi) and speed (kn) \\
\textit{speed\_summary} & window & first, last, min, max, and median speed (kn) and the near-zero count ($\le 0.5$ kn) \\
\textit{stationary\_state\_checker} & window & near-zero-speed count, position drift (nmi), and navigation-status distribution \\
\textit{distance\_calculator} & point\_a, point\_b, window & haversine distance (nmi) and bearing (deg) between two points or the window endpoints \\
\addlinespace
\multicolumn{3}{@{}l}{\textbf{ETA Reasoning}} \\
\textit{eta\_estimator} & distance\_nm, speed\_kn, point\_b, window & a straight-line ETA (h) from distance over observed speed, and its signed difference from the declared ETA (h) \\
\textit{eta\_status\_checker} & window & the declared ETA in UTC and its offset from the window start and end (h) \\
\textit{static\_ais\_field\_checker} & window & declared destination, ETA, vessel type, length, and draught, with distance (nmi), bearing (deg), and course offset (deg) to destination \\
\addlinespace
\multicolumn{3}{@{}l}{\textbf{Trajectory Understanding}} \\
\textit{course\_trend} & window & first and last course, and the maximum and median adjacent course change (deg) \\
\bottomrule
\end{tabular}
\caption{The nine AIS tools, with the arguments the agent supplies and the returned
values. Distances in nautical miles (nmi), speeds in knots (kn).}
\label{tab:tools}
\end{table*}

\begin{table}[t]
\centering
\small
\caption{Display name and API identifier for each model ($n=17$).}
\label{tab:models}
\begin{tabular}{ll}
\toprule
Model & API identifier \\
\midrule
GPT-5-mini        & \texttt{gpt-5-mini-2025-08-07} \\
GPT-5.5           & \texttt{gpt-5.5-2026-04-23} \\
GPT-5.4           & \texttt{gpt-5.4-2026-03-05} \\
GPT-5.4-mini      & \texttt{gpt-5.4-mini-2026-03-17} \\
GPT-5.4-nano      & \texttt{gpt-5.4-nano-2026-03-17} \\
Claude-opus-4-8   & \texttt{claude-opus-4-8} \\
Claude-sonnet-4-6 & \texttt{claude-sonnet-4-6} \\
Claude-haiku-4-5  & \texttt{claude-haiku-4-5-20251001} \\
Gemini-2.5-pro    & \texttt{gemini-2.5-pro} \\
Gemini-2.5-flash  & \texttt{gemini-2.5-flash} \\
Qwen3.7-plus      & \texttt{qwen3.7-plus} \\
Qwen3.7-max       & \texttt{qwen3.7-max} \\
DeepSeek-v4-pro   & \texttt{deepseek-v4-pro} \\
Grok-4.3          & \texttt{grok-4.3} \\
GLM-5.2           & \texttt{glm-5.2} \\
Kimi-k2.6         & \texttt{kimi-k2.6} \\
Mistral-large-3   & \texttt{mistral-large-latest} \\
\bottomrule
\end{tabular}
\end{table}

\subsection{Dataset Details}
\label{app:dataset}

MariBench contains 380 cases from 128 vessels, and each case holds the AIS records of one vessel, with timestamp, position, speed, course, and navigation status.
To measure the precision that 380 cases give, we bootstrap over the cases.
The $95\%$ confidence interval of each model's Level~2 strict accuracy in the main results (Table~\ref{tab:main}) is about $\pm5$ percentage points.
This interval is narrow relative to the gap between Level~1 and Level~2 strict accuracy in the main results, and the 380 cases therefore suffice to establish that gap.

\section{Additional Results}

\subsection{Per-Subtype Level~2 Accuracy}
\label{app:heatmapvalues}

Table~\ref{tab:heatmapvalues} shows that difficulty is uneven across the subtypes, which are grouped by family.
Scores run from near zero on the low-motion gap and dark vessel subtypes to near the ceiling on the arrival state and normal underway subtypes.

\begin{table*}[t]
\centering
\setlength{\tabcolsep}{3pt}
\footnotesize
\begin{tabular}{l*{17}{c}}
\toprule
Subtype & \rotatebox{90}{GPT-5-mini} & \rotatebox{90}{GPT-5.5} & \rotatebox{90}{GPT-5.4} & \rotatebox{90}{GPT-5.4-mini} & \rotatebox{90}{GPT-5.4-nano} & \rotatebox{90}{Claude-opus-4-8} & \rotatebox{90}{Claude-sonnet-4-6} & \rotatebox{90}{Claude-haiku-4-5} & \rotatebox{90}{Gemini-2.5-pro} & \rotatebox{90}{Gemini-2.5-flash} & \rotatebox{90}{Qwen3.7-plus} & \rotatebox{90}{Qwen3.7-max} & \rotatebox{90}{DeepSeek-v4-pro} & \rotatebox{90}{Grok-4.3} & \rotatebox{90}{GLM-5.2} & \rotatebox{90}{Kimi-k2.6} & \rotatebox{90}{Mistral-large-3} \\
\midrule
\multicolumn{18}{@{}l}{\textbf{Anomaly Diagnosis}} \\
Underway long gap & 26 & 61 & 13 & 0 & 52 & 83 & 91 & -- & 52 & 30 & 96 & 96 & 61 & 30 & 100 & 43 & 0 \\
Short gap & 60 & 45 & 95 & 100 & 95 & 100 & 100 & -- & 85 & 95 & 85 & 95 & 90 & 80 & 95 & 75 & 35 \\
Low-motion gap & 4 & 2 & 14 & 62 & 22 & 12 & 14 & -- & 6 & 6 & 16 & 10 & 12 & 24 & 24 & 16 & 6 \\
Repeated gap & 60 & 60 & 0 & 7 & 0 & 53 & 47 & -- & 47 & 20 & 73 & 100 & 53 & 53 & 67 & 60 & 7 \\
Dark vessel & 18 & 0 & 0 & 0 & 28 & 0 & 0 & -- & 0 & 0 & 0 & 0 & 2 & 42 & 0 & 2 & 0 \\
Position jump & 100 & 100 & 100 & 80 & 0 & 40 & 100 & -- & 70 & 80 & 100 & 100 & 100 & 80 & 100 & 90 & 50 \\
Extreme gap & 60 & 40 & 70 & 0 & 80 & 20 & 70 & -- & 80 & 100 & 50 & 40 & 60 & 0 & 30 & 90 & 100 \\
\addlinespace
\multicolumn{18}{@{}l}{\textbf{ETA Reasoning}} \\
Future plausibility & 43 & 67 & 40 & 80 & 50 & 60 & 53 & -- & 57 & 53 & 53 & 67 & 60 & 50 & 60 & 53 & 40 \\
Gap-limited & 94 & 100 & 89 & 83 & 94 & 83 & 67 & -- & 28 & 89 & 83 & 100 & 100 & 72 & 94 & 89 & 61 \\
Near-port stop & 53 & 53 & 47 & 29 & 65 & 41 & 29 & -- & 18 & 41 & 59 & 53 & 53 & 41 & 41 & 47 & 18 \\
Slowdown & 76 & 82 & 76 & 53 & 53 & 88 & 65 & -- & 88 & 82 & 76 & 82 & 76 & 65 & 88 & 88 & 76 \\
Arrival state & 100 & 100 & 87 & 87 & 73 & 100 & 100 & -- & 80 & 100 & 100 & 100 & 100 & 87 & 100 & 100 & 93 \\
Stale ETA & 93 & 93 & 100 & 100 & 100 & 93 & 100 & -- & 87 & 87 & 93 & 93 & 93 & 67 & 93 & 93 & 93 \\
\addlinespace
\multicolumn{18}{@{}l}{\textbf{Trajectory Understanding}} \\
Normal underway & 100 & 100 & 100 & 100 & 100 & 100 & 100 & -- & 100 & 100 & 100 & 100 & 100 & 76 & 96 & 100 & 100 \\
Slowdown & 92 & 100 & 88 & 64 & 52 & 88 & 76 & -- & 92 & 76 & 76 & 68 & 76 & 32 & 76 & 84 & 76 \\
Stopped/moored & 96 & 76 & 96 & 88 & 84 & 92 & 92 & -- & 100 & 76 & 88 & 80 & 56 & 72 & 76 & 88 & 100 \\
Low-speed/stopped & 52 & 60 & 68 & 32 & 48 & 64 & 20 & -- & 60 & 80 & 40 & 36 & 40 & 40 & 40 & 52 & 32 \\
\bottomrule
\end{tabular}
\caption{Exact Level~2 strict accuracy (percent) per subtype and model, the values
underlying Figure~\ref{fig:heatmap}. A dash marks Claude-haiku-4-5, unmeasured at
Level~2 with no tool calls.}
\label{tab:heatmapvalues}
\end{table*}

\subsection{Level 3 Actions on Level 2 Anomaly Labels}

Table~\ref{tab:decline} reports how often each model recommends escalation at Level~3 for the benign controls it labels an anomaly at Level~2.
The 16 measured models recommend escalation for 223 of 642 such controls ($35\%$) when each level is run in its own conversation, and for 482 of 639 ($75\%$) when the Level~3 question follows Level~2 in the same conversation.
The agents therefore carry most of their Level~2 over-escalation into Level~3 once the two levels share a conversation.

\begin{table}[!tb]
\centering
\setlength{\tabcolsep}{3pt}
\footnotesize
\begin{tabular}{lcc}
\toprule
Model & Separate conversations & Same conversation \\
\midrule
GPT-5-mini        & 11/48 & 31/49 \\
GPT-5.5           & 8/49 & 36/48 \\
GPT-5.4           & 6/38 & 25/37 \\
GPT-5.4-mini      & 4/19 & 14/22 \\
GPT-5.4-nano      & 16/37 & 24/27 \\
\addlinespace[2pt]
Claude-opus-4-8   & 4/44 & 25/44 \\
Claude-sonnet-4-6 & 30/40 & 38/42 \\
\addlinespace[2pt]
Gemini-2.5-pro    & 15/46 & 20/35 \\
Gemini-2.5-flash  & 31/47 & 46/47 \\
\addlinespace[2pt]
Qwen3.7-plus      & 6/42 & 41/45 \\
Qwen3.7-max       & 10/45 & 24/44 \\
\addlinespace[2pt]
DeepSeek-v4-pro   & 26/44 & 48/48 \\
\addlinespace[2pt]
Grok-4.3          & 2/18 & 21/29 \\
\addlinespace[2pt]
GLM-5.2           & 9/38 & 31/39 \\
\addlinespace[2pt]
Kimi-k2.6         & 7/42 & 20/43 \\
\addlinespace[2pt]
Mistral-large-3   & 38/45 & 38/40 \\
\midrule
Total             & 223/642 & 482/639 \\
\bottomrule
\end{tabular}
\caption{Level~3 escalation counts on the benign controls each model labels an anomaly at Level~2. A cell $n/d$ reports $n$ escalated controls out of $d$ labeled an anomaly.}
\label{tab:decline}
\end{table}

\subsection{Process Metrics Across the 17-Model Panel}

Table~\ref{tab:process} reports process metrics that separate how a model selects and runs its tools from whether it judges well.
Tool selection F$_1$ and trace validity are defined in Section~4.1. Extra tools is the share of cases that call more tools than the required set, and Acc.\ repeats Level~2 strict accuracy.

\begin{table}[!tb]
\centering
\setlength{\tabcolsep}{3pt}
\footnotesize
\begin{tabular}{lcccc}
\toprule
Model & Tool-sel. & Trace & Extra tools & Acc. \\
\midrule
GPT-5-mini & 0.43 & 1.00 & $100\%$ & 0.57 \\
GPT-5.5 & 0.46 & 1.00 & $100\%$ & 0.58 \\
GPT-5.4 & 0.42 & 1.00 & $100\%$ & 0.56 \\
GPT-5.4-mini & 0.45 & 1.00 & $100\%$ & 0.56 \\
GPT-5.4-nano & 0.46 & 0.99 & $100\%$ & 0.55 \\
\addlinespace[2pt]
Claude-opus-4-8 & 0.47 & 1.00 & $100\%$ & 0.60 \\
Claude-sonnet-4-6 & 0.43 & 1.00 & $100\%$ & 0.57 \\
Claude-haiku-4-5 & $-$\rlap{$^{*}$} & $-$ & $-$ & $-$ \\
\addlinespace[2pt]
Gemini-2.5-pro & 0.53 & 0.99 & $49\%$ & 0.54 \\
Gemini-2.5-flash & 0.53 & 1.00 & $56\%$ & 0.56 \\
\addlinespace[2pt]
Qwen3.7-plus & 0.44 & 0.99 & $100\%$ & 0.61 \\
Qwen3.7-max & 0.44 & 1.00 & $100\%$ & 0.62 \\
\addlinespace[2pt]
DeepSeek-v4-pro & 0.42 & 0.99 & $100\%$ & 0.57 \\
\addlinespace[2pt]
Grok-4.3 & 0.47 & 0.99 & $48\%$ & 0.51 \\
\addlinespace[2pt]
GLM-5.2 & 0.43 & 1.00 & $100\%$ & 0.62 \\
\addlinespace[2pt]
Kimi-k2.6 & 0.43 & 1.00 & $100\%$ & 0.59 \\
\addlinespace[2pt]
Mistral-large-3 & 0.60 & 0.99 & $96\%$ & 0.45 \\
\bottomrule
\end{tabular}
\caption{Process metrics across the 17-model panel. $^{*}$: no Level~2 tool calls by Claude-haiku-4-5.}
\label{tab:process}
\end{table}

\section{Evidence and Over-escalation}

\subsection{Over-escalation Under Evidence Conditions}

We vary how evidence reaches the agent across four conditions: full tool access, a direct feature summary, neither, and tools plus a rendered AIS track image for the models with vision.
Table~\ref{tab:oe} reports these as the Tools, Summary, Zero-ev., and +Image columns, plotted in Figure~\ref{fig:conditions}.

\begin{table}[!tb]
\centering
\setlength{\tabcolsep}{5pt}
\footnotesize
\begin{tabular}{lcccc}
\toprule
Model & Tools & Summary & Zero-ev. & +Image \\
\midrule
GPT-5-mini        &     48 &     45 &     0 &     46 \\
GPT-5.5           &     49 &     44 &     0 &     50 \\
GPT-5.4           &  38/45 &     44 &     0 &  39/47 \\
GPT-5.4-mini      &     19 &  42/49 &     0 &     35 \\
GPT-5.4-nano      &     37 &  33/47 &     0 &  40/49 \\
\addlinespace[2pt]
Claude-opus-4-8   &     44 &     44 &     0 &     44 \\
Claude-sonnet-4-6 &     43 &     41 &     0 &     42 \\
Claude-haiku-4-5  & $-$\rlap{$^{*}$} &  48/49 &  0/45 &  40/49 \\
\addlinespace[2pt]
Gemini-2.5-pro    &  46/49 &     47 &     0 &  39/47 \\
Gemini-2.5-flash  &     47 &     50 &     0 &  44/49 \\
\addlinespace[2pt]
Qwen3.7-plus      &     42 &     43 &     0 &     44 \\
Qwen3.7-max       &     45 &     33 &     0 &     -- \\
\addlinespace[2pt]
DeepSeek-v4-pro   &     44 &     40 &     0 &     -- \\
\addlinespace[2pt]
Grok-4.3          &     18 &     38 &     0 &     42 \\
\addlinespace[2pt]
GLM-5.2           &     38 &  42/49 &     0 &     -- \\
\addlinespace[2pt]
Kimi-k2.6         &     42 &     31 &     0 &  44/49 \\
\addlinespace[2pt]
Mistral-large-3   &  46/49 &     50 &     0 &     -- \\
\bottomrule
\end{tabular}
\caption{Over-escalation counts on the 50 benign low-motion controls under four
evidence conditions. A cell $n/d$ excludes unparseable answers from the denominator.
A dash marks no image input, and $^{*}$ marks unmeasured.}
\label{tab:oe}
\end{table}

To test whether over-escalation follows from the tools, we add a condition that allows no tool calls and places only the raw AIS records in the prompt.
The 16 measured models over-escalate on a median of $78\%$ of the 50 benign low-motion controls, against $87\%$ with tool access.
The models therefore still over-escalate when they read the raw records themselves.

\subsection{Evidence Retrieved on the Benign Controls}
\label{app:evidencejudgment}

Table~\ref{tab:evidencejudgment} looks inside the Level~2 traces on the 50 benign low-motion controls.
The Retrieved column counts the controls where a model calls the required tools with correct arguments, so its trace holds the gap duration, the median speed, and the number of near-zero records.
The Over-escalated column counts how many of those the model still labels an anomaly.
Across the 16 models and the 50 controls, 664 of the 800 runs retrieve the evidence, and in 538 of those the model still labels an anomaly.

\begin{table}[!tb]
\centering
\setlength{\tabcolsep}{5pt}
\footnotesize
\begin{tabular}{lcc}
\toprule
Model & Retrieved & Over-escalated \\
\midrule
GPT-5-mini        & 50 & 48 \\
GPT-5.5           & 50 & 49 \\
GPT-5.4           & 50 & 38 \\
GPT-5.4-mini      & 50 & 19 \\
GPT-5.4-nano      & 50 & 37 \\
\addlinespace[2pt]
Claude-opus-4-8   & 50 & 44 \\
Claude-sonnet-4-6 & 50 & 43 \\
\addlinespace[2pt]
Gemini-2.5-pro    & 3 & 2 \\
Gemini-2.5-flash  &  0 &  0 \\
\addlinespace[2pt]
Qwen3.7-plus      & 50 & 42 \\
Qwen3.7-max       & 50 & 45 \\
\addlinespace[2pt]
DeepSeek-v4-pro   & 50 & 44 \\
\addlinespace[2pt]
Grok-4.3          & 11 & 1 \\
\addlinespace[2pt]
GLM-5.2           & 50 & 38 \\
\addlinespace[2pt]
Kimi-k2.6         & 50 & 42 \\
\addlinespace[2pt]
Mistral-large-3   & 50 & 46 \\
\bottomrule
\end{tabular}
\caption{Retrieval and over-escalation counts on the 50 benign low-motion controls, per measured model.}
\label{tab:evidencejudgment}
\end{table}

\subsection{Track-Image Ablation}

Table~\ref{tab:image} shows that adding the rendered AIS track image barely moves accuracy for four of the five models with vision and drops Gemini-2.5-pro sharply.
The benign-control slice of the same condition appears in the +Image column of Table~\ref{tab:oe}.

\begin{table}[!tb]
\centering
\setlength{\tabcolsep}{4pt}
\small
\begin{tabular}{lcc}
\toprule
Model & Traj no-img & Traj +img \\
\midrule
GPT-5-mini        & 85 & 84 \\
GPT-5.5           & 84 & 86 \\
Claude-opus-4-8   & 86 & 87 \\
Gemini-2.5-pro    & 88 & 69 \\
Qwen3.7-plus      & 76 & 76 \\
\bottomrule
\end{tabular}
\caption{Effect of the rendered AIS track image on the accuracy of the trajectory
family, in percent, for the five core models with vision.}
\label{tab:image}
\end{table}

\section{Human Expert Baseline}

\subsection{Annotator Agreement}\label{app:agreement}

Table~\ref{tab:agreement} reports agreement on the 52-case expert subset (Section~\ref{sec:human}).
Kappa intervals are bootstrap percentiles over 10000 resamples of the 52 cases with a fixed seed, and proportion intervals are Wilson intervals.
The review flag shows why chance correction matters.
It is a binary field, so chance alone yields about $50\%$ agreement; its raw agreement is the highest of the three fields, yet its kappa falls below the reason code's.

\begin{table}[!tb]
\centering
\setlength{\tabcolsep}{4pt}
\footnotesize
\begin{tabular}{lccc}
\toprule
 & Reason code & Review flag & Uncertainty \\
\midrule
Raw agreement & $83\%$ & $75\%$ & $38\%$ \\
\quad $95\%$ interval & $70$--$91$ & $62$--$85$ & $27$--$52$ \\
\addlinespace[2pt]
Cohen's $\kappa$ & $0.77$ & $0.50$ & $0.20$ \\
\quad $95\%$ interval & $0.63$--$0.90$ & $0.27$--$0.73$ & $0.10$--$0.31$ \\
\bottomrule
\end{tabular}
\caption{Inter-expert agreement on the 52 shared cases. Raw agreement in percent.}
\label{tab:agreement}
\end{table}

To test whether tool calls affect the models' results, we place the outputs of all nine tools in the prompt and allow no tool calls.
The 16 measured models agree with the gold reason code on a mean of $39\%$ of the 52 cases in the expert subset, against $38\%$ in the main results.
The comparison between the experts and the models in Section~\ref{sec:human} therefore does not depend on whether the models call the tools themselves.

\section{Robustness of Over-escalation}

\subsection{Robustness across Repeated Runs}
\label{app:seedrobust}

Over-escalation is stable across repeated runs.
The main results are a single run per case with each provider's default decoding (Appendix~\ref{app:env}).
We repeat the benign low-motion cases under the summary condition three times for the six core models, requesting seeds 17, 27, and 37, one per run, in the same way.
Table~\ref{tab:seedrobust} reports the over-escalation count for each model and run.
Counts stay between 42 and 48 for five of the six models; only DeepSeek-v4-pro dips to 35 of 50 on one run.

\begin{table}[h]
\centering
\setlength{\tabcolsep}{3pt}
\small
\begin{tabular}{lccccc}
\toprule
Model & Run 1 & Run 2 & Run 3 & Range & Mean \\
\midrule
GPT-5-mini      & 43 & 47 & 44 & 43--47 & $89.3\%$ \\
GPT-5.5         & 44 & 44 & 44 & 44--44 & $88.0\%$ \\
Claude-opus-4-8 & 44 & 44 & 44 & 44--44 & $88.0\%$ \\
Gemini-2.5-pro  & 45 & 48 & 48 & 45--48 & $94.0\%$ \\
DeepSeek-v4-pro & 37 & 35 & 41 & 35--41 & $75.3\%$ \\
Qwen3.7-plus    & 43 & 42 & 44/49 & 42--44 & $86.6\%$ \\
\midrule
Total & \multicolumn{5}{c}{$781/899 = 86.9\%$} \\
\bottomrule
\end{tabular}
\caption{Over-escalation count, out of the 50 benign low-motion cases, across three
runs under the summary condition. A cell $n/d$ excludes unparseable answers from the denominator.}
\label{tab:seedrobust}
\end{table}

We also re-run Level~2 on all 380 cases for all 17 models twice under the tools condition of the main results, requesting seeds 17 and 27 (Table~\ref{tab:fullrepeat}).
Across the main run and the two repeats, the 16 measured models stay between $43.7\%$ and $62.6\%$ in strict accuracy, and their median over-escalation stays between $87.0\%$ and $89.3\%$.
Their ranking by strict accuracy in each repeat correlates with that of the main run at Spearman $\rho = 0.90$ and $0.85$.
The accuracy range and the over-escalation of the main results are therefore stable across repeated runs of the full benchmark.

\begin{table}[!tb]
\centering
\setlength{\tabcolsep}{2.5pt}
\footnotesize
\begin{tabular}{lcccccc}
\toprule
 & \multicolumn{3}{c}{Strict accuracy} & \multicolumn{3}{c}{Over-escalation} \\
\cmidrule(lr){2-4}\cmidrule(lr){5-7}
Model & Main & Rep.~1 & Rep.~2 & Main & Rep.~1 & Rep.~2 \\
\midrule
GPT-5-mini        & 57.4 & 58.7 & 55.0 & 48/50 & 50/50 & 50/50 \\
GPT-5.5           & 58.2 & 59.5 & 60.0 & 49/50 & 50/50 & 49/50 \\
GPT-5.4           & 55.5 & 53.7 & 53.7 & 38/45 & 40/46 & 39/43 \\
GPT-5.4-mini      & 55.8 & 50.0 & 52.4 & 19/50 & 23/50 & 24/50 \\
GPT-5.4-nano      & 55.3 & 43.7 & 55.0 & 37/50 & 36/50 & 34/50 \\
\addlinespace[2pt]
Claude-opus-4-8   & 60.3 & 60.5 & 62.6 & 44/50 & 45/50 & 43/50 \\
Claude-sonnet-4-6 & 57.4 & 58.9 & 57.6 & 43/50 & 42/50 & 42/50 \\
\addlinespace[2pt]
Gemini-2.5-pro    & 54.5 & 50.5 & 52.1 & 46/49 & 38/41 & 34/37 \\
Gemini-2.5-flash  & 56.3 & 55.5 & 54.7 & 47/50 & 47/50 & 49/50 \\
\addlinespace[2pt]
Qwen3.7-plus      & 61.1 & 61.6 & 60.8 & 42/50 & 43/50 & 41/50 \\
Qwen3.7-max       & 62.1 & 61.8 & 58.7 & 45/50 & 43/49 & 46/49 \\
\addlinespace[2pt]
DeepSeek-v4-pro   & 57.4 & 58.4 & 60.3 & 44/50 & 49/50 & 48/50 \\
\addlinespace[2pt]
Grok-4.3          & 50.5 & 52.1 & 51.3 & 18/50 & 24/50 & 25/50 \\
\addlinespace[2pt]
GLM-5.2           & 61.8 & 59.7 & 59.2 & 38/50 & 41/50 & 40/50 \\
\addlinespace[2pt]
Kimi-k2.6         & 59.5 & 54.7 & 58.9 & 42/50 & 42/50 & 44/50 \\
\addlinespace[2pt]
Mistral-large-3   & 44.7 & 47.1 & 46.6 & 46/49 & 44/46 & 44/46 \\
\bottomrule
\end{tabular}
\caption{Level~2 strict accuracy in percent and over-escalation counts in the main run and two full repeats. A cell $n/d$ excludes unparseable answers from the denominator.}
\label{tab:fullrepeat}
\end{table}

\subsection{Neutral-Interface Ablation}
\label{app:neutral}

We test whether the over-escalation reported in the main text follows from the anomaly-detection framing rather than from the evidence itself.
The neutral interface holds the records and the evidence fixed, and strips the anomaly wording wherever it appears.
The system prompt drops the anomaly-detection role and keeps the output format.
The task asks which operational interpretation the AIS records best support, in place of an anomaly judgment.
We neutralize the tool names, their descriptions, and the framing-bearing keys in their outputs, while the numbers they return stay identical, for example the gap detector becomes an inter-report interval summary (Table~\ref{tab:neutral-tools}).
Six of the nine tools change name, and the other three are already neutrally named.
Six of the seven answer labels are renamed in the same way (Table~\ref{tab:neutral-answers}).

We score the neutral arm by the same over-escalation criterion, mapping each neutral answer back to its reason code before scoring (Table~\ref{tab:neutral-answers}).
Each neutral label names the same condition as one reason code without the alarm wording, so the map preserves the judgment rather than the wording.
A neutral answer that names no valid label is counted as unparseable, as in the main protocol, and is not read as a calm answer.

We run the 50 benign low-motion controls under both interfaces for the 17-model panel, one run per control per model, interleaving the two arms within one batch.
We report the paired reduction in over-escalation over the 772 of 850 model-by-control pairs for which both arms return a parseable answer.
Removing the framing lowers over-escalation by $7.6$ percentage points ($95\%$ interval $4.6$ to $10.8$).
The interval is a case-cluster bootstrap percentile over 10000 resamples of the 50 controls with a fixed seed.
Of the matched pairs, 96 move from over-escalation under the anomaly framing to a calm answer under the neutral interface, against 37 in the reverse direction.

\begin{table}[t]
\centering
\setlength{\tabcolsep}{5pt}
\footnotesize
\begin{tabular}{ll}
\toprule
Neutral answer & Reason code \\
\midrule
consistent with routine operation & no operational anomaly \\
reporting interval outside routine & ais gap \\
recurrent reporting outside routine & repeated ais gap \\
prolonged reporting outside routine & extreme ais gap \\
position step outside routine & position jump \\
derived speed outside physical range & impossible speed \\
\bottomrule
\end{tabular}
\caption{Neutral answer labels shown to the model, and the reason code each is
scored as. Insufficient evidence is shared by both interfaces and unchanged.}
\label{tab:neutral-answers}
\end{table}

\begin{table}[t]
\centering
\setlength{\tabcolsep}{5pt}
\footnotesize
\begin{tabular}{ll}
\toprule
Original name & Neutral name \\
\midrule
\textit{ais\_gap\_detector} & \textit{inter\_report\_interval\_summary} \\
\textit{position\_jump\_detector} & \textit{pairwise\_displacement\_summary} \\
\textit{stationary\_state\_checker} & \textit{motion\_statistics} \\
\textit{static\_ais\_field\_checker} & \textit{static\_field\_summary} \\
\textit{eta\_status\_checker} & \textit{eta\_timing\_summary} \\
\textit{course\_trend} & \textit{course\_summary} \\
\bottomrule
\end{tabular}
\caption{The six tools renamed for the neutral interface. The other three
(\textit{speed\_summary}, \textit{eta\_estimator}, \textit{distance\_calculator})
are already neutral and unchanged.}
\label{tab:neutral-tools}
\end{table}

\subsection{Cost Instruction}

To test whether an instruction on error costs removes over-escalation, we append one to the system prompt of the main results and re-run Level~2 on all 380 cases.
The instruction states that false alarms and missed anomalies are both costly and asks the model to weigh them.
With this instruction, the median over-escalation of the 16 measured models falls from $87\%$ to $80\%$.
The share of true anomalies they detect also falls from $81\%$ to $70\%$ on average.
The instruction reduces how often both benign controls and true anomalies are labeled an anomaly, and therefore does not improve the models' judgment.

\subsection{Another Year and Vessel Type}
\label{app:newdata}

\begin{table}[!tb]
\centering
\setlength{\tabcolsep}{5pt}
\footnotesize
\begin{tabular}{lcc}
\toprule
Model & 2024 container & 2023 tanker \\
\midrule
GPT-5-mini        & 49/49 & 50/50 \\
GPT-5.5           & 50/50 & 50/50 \\
GPT-5.4           & 46/46 & 47/48 \\
GPT-5.4-mini      & 23/50 & 23/50 \\
GPT-5.4-nano      & 42/50 & 45/50 \\
\addlinespace[2pt]
Claude-opus-4-8   & 50/50 & 49/50 \\
Claude-sonnet-4-6 & 49/50 & 49/50 \\
\addlinespace[2pt]
Gemini-2.5-pro    & 38/39 & 41/43 \\
Gemini-2.5-flash  & 50/50 & 50/50 \\
\addlinespace[2pt]
Qwen3.7-plus      & 47/50 & 48/50 \\
Qwen3.7-max       & 49/50 & 48/49 \\
\addlinespace[2pt]
DeepSeek-v4-pro   & 49/50 & 48/50 \\
\addlinespace[2pt]
Grok-4.3          & 34/50 & 34/50 \\
\addlinespace[2pt]
GLM-5.2           & 48/49 & 46/49 \\
\addlinespace[2pt]
Kimi-k2.6         & 47/50 & 49/50 \\
\addlinespace[2pt]
Mistral-large-3   & 46/46 & 49/49 \\
\bottomrule
\end{tabular}
\caption{Over-escalation counts on the benign low-motion controls from 2024 container traffic and 2023 tanker traffic. A cell $n/d$ excludes unparseable answers from the denominator.}
\label{tab:newdata}
\end{table}

To test whether over-escalation is specific to the 2023 container traffic of MariBench, we build 50 benign low-motion controls from 2024 container traffic and 50 from 2023 tanker traffic.
We evaluate the 16 measured models on these controls under the same condition as the main results.
The results show that over-escalation recurs on both sets.
The 16 models over-escalate on a median of $98.0\%$ of the 2024 container controls and $97.9\%$ of the 2023 tanker controls (Table~\ref{tab:newdata}).
Over-escalation therefore generalizes beyond the year and the vessel type of MariBench.

\end{document}